\documentclass[conference]{IEEEtran}
\usepackage{times}
\usepackage[numbers]{natbib}
\usepackage[bookmarks=true,hidelinks]{hyperref}
\usepackage{amsmath,amssymb}
\usepackage{graphicx}
\usepackage{booktabs}
\usepackage{xcolor}
\usepackage{tikz}
\usepackage{comment}
\usepackage{orcidlink}
\usetikzlibrary{arrows.meta,positioning,shapes.geometric}
\IEEEoverridecommandlockouts

\newcommand{\msd}[2]{#1(#2)}

\hypersetup{pdfkeywords={Robot perception, 3D scene graphs, occlusion reasoning, rotation equivariance, viewpoint selection, agricultural robotics}}

\begin{document}

\title{Geometry-Aware 3D Scene Graphs for Occlusion Reasoning in Agricultural Robotics}
\author{
\IEEEauthorblockN{
Aurora Rossi\textsuperscript{1,3}\,\orcidlink{0009-0001-3302-0468},
Rohit Menon\textsuperscript{1,2,3}\,\orcidlink{0000-0001-9724-1182},
Petra Mutzel\textsuperscript{1,3}\,\orcidlink{0000-0001-7621-971X},
Maren Bennewitz\textsuperscript{1,2,3}\,\orcidlink{0000-0003-4343-3028}
}
\IEEEauthorblockA{
\textsuperscript{1}University of Bonn, Bonn, Germany\\
\textsuperscript{2}Center for Robotics,
University of Bonn, Bonn, Germany\\
\textsuperscript{3}Lamarr Institute for Machine Learning and
Artificial Intelligence, Bonn, Germany
}

\thanks{
A. Rossi acknowledges support from the Deutsche
Forschungsgemeinschaft (DFG, German Research Foundation) -- Project-ID 511713970 -- CRC 1639 NuMeriQS. This work was partially funded by the Deutsche Forschungsgemeinschaft (DFG, German Research Foundation) under Germany’s Excellence Strategy, EXC-2070 -- 390732324 -- PhenoRob, under grant 459376902 – AID4Crops, and by the BMBF within the Robotics Institute Germany, grant No. 16ME0999.
}}
\maketitle

\begin{abstract}
Robots that harvest or monitor fruits must consider the visibility of the
fruits and occlusions caused by leaves.
Although this problem has inherent geometric symmetries, 
existing learned models do not explicitly exploit them. 
We analyze how respecting these symmetries affects not 
only prediction consistency but also the architectural 
complexity. We show that, with an appropriate geometric representation, a simple per-organ linear projection followed by leaf self-attention 
matches the leaf-ranking performance of state-of-the-art graph neural network (GNN) architectures. 
Combined with a Vector Neuron (VN) encoder, the model guarantees 
invariant occlusion predictions and equivariant viewpoint 
selection under rotations about gravity. It achieves 0.942 
NDCG@3 at both 0° and 90°, whereas the scene-graph model SG-DOR \cite{sgdor} drops from 0.906 to 0.817. Trained only on synthetic peppers, it 
transfers without fine-tuning to real tomato and maize 
scans (0.939 and 0.833 versus 0.412 and 0.615), outperforming SG-DOR even after it is fine-tuned on these crops.
In iterative viewpoint selection, starting from a 
single partial view, it finds a view with less than 20\% occlusion for
96.9\% of fruits within three choices.
\end{abstract}

\IEEEpeerreviewmaketitle

\section{Introduction}

A robot that harvests or monitors fruit needs a point of view from which a sufficient portion of the fruit is visible
\cite{kootstra2021,arad2020}.
In dense foliage, the visibility of the fruit depends on the point of view and the positions of the surrounding leaves. Estimating the visible fraction helps the robot select suitable viewpoints, while identifying occluding leaves helps it decide which leaves to move. Menon et al. \cite{sgdor} formulated this problem within a scene-graph learning framework and introduced SG-DOR, a model that predicts fruit occlusion, ranks occluding leaves, and identifies physical attachments between plant organs from a segmented point cloud.
%

%Building upon their problem formulation, we investigate whether explicitly incorporating geometric symmetries improves rotational robustness and reduces the need for complex graph-based architectures.
We analyze this problem through its geometric symmetries and ask which parts
of a learned occlusion model are actually needed once these symmetries are
respected.
Assuming that the direction of gravity is known, rotating both the plant and the camera around the gravity axis does not modify their relative geometry. Therefore, the occlusion scores should be invariant under such rotations, while the predicted viewing direction should transform consistently with the rotation, hence be equivariant. Incorporating these symmetries into the model ensures that the robot makes consistent perception and viewpoint selection 
decisions under changes in scene orientation, rather than 
requiring the model to learn these properties from data. The original SG-DOR model does not explicitly account for these geometric symmetries. In particular, its choice of reference frame does not guarantee rotational invariance of the geometric features, and its architecture does not enforce rotational equivariance.
Using SG-DOR as a representative learned model, we first identify where it
breaks these symmetries: organ centers are regressed from invariant
features, and organ extents are measured along world axes.
%We first investigate the limitations of SG-DOR by analyzing its performance under rotations. 
We then introduce a new coordinate representation that explicitly accounts for the geometric symmetries of the problem. Building on this representation, we investigate several architectural alternatives, ranging from GNN-based models to simpler per-organ transformations. Our analysis leads to a simplified architecture consisting of a linear projection followed by the SG-DOR self-attention layer.
With a Vector Neuron encoder, the resulting model is invariant by
construction.
A model for crop monitoring should also generalize to crops not encountered during training. We therefore train our models on synthetic sweet pepper plants and evaluate them on real tomato and maize scans from Crops3D~\cite{crops3d}. 
Without any fine-tuning, the proposed models outperform SG-DOR on both crops, even when SG-DOR is fine-tuned on the target crop.
%These experiments assess generalization across both plant species and data sources. \\
The contributions of this work are:
\begin{itemize}
\item We analyze the rotational symmetries of occlusion reasoning for fruit
viewpoint selection, identify where a learned scene-graph model breaks them,
and introduce a rotation-equivariant fruit reference frame that ensures
invariance of relative organ positions and extents under rotations around
the gravity axis.
%We identify the limitations of SG-DOR with respect to rotational symmetries and introduce a rotation-equivariant fruit reference frame that ensures invariance of relative organ positions and extents under rotations around the gravity axis.
\begin{comment}
\item We identify the limitations of SG-DOR with respect to 
rotational symmetries and introduce a geometric representation 
that preserves the desired invariance properties.
\end{comment}

\item We systematically investigate the interplay between geometric 
representations and architectural choices, showing that a simple linear projection followed by leaf self-attention gives similar leaf-ranking scores to a \mbox{GNN-based} backbone. We also provide intuition for why the GNN may be redundant, based on the fact that self-attention performs message passing over a complete graph.

\item We show that models trained only on synthetic peppers transfer without fine-tuning to real tomato and maize scans and outperform SG-DOR even after it is fine-tuned on these crops.
%We show that models trained only on synthetic peppers transfer
%without fine-tuning to real tomato and maize scans.
%We evaluate the proposed model in terms of occluding leaf ranking, viewpoint selection, rotational consistency, and generalization from synthetic to real crops.

\item We conduct a pilot study on iterative viewpoint selection 
from partial point clouds: starting from a single view, our simplest 
architecture finds a view with less than 20\% 
occlusion for approximately 96.9\% of fruits within three selections, while its leaf-ranking NDCG@3 increases from 0.763 to 0.881 as new views are acquired.
\end{itemize}
\begin{figure*}[t]
\centering
\resizebox{\textwidth}{!}{%
\begin{tikzpicture}[
  font=\footnotesize,
  card/.style={draw=black!48, fill=black!3, rounded corners=3pt,
    align=center, inner xsep=2.5pt, inner ysep=5pt, minimum height=11mm},
  features/.style={card, draw=blue!60!black, fill=blue!6},
  geometry/.style={card, draw=teal!75!black, fill=teal!6},
  occlusion/.style={card, draw=violet!78!black, fill=violet!7},
  arrow/.style={-{Latex[length=1.7mm,width=1.2mm]}, draw=black!72, line width=.65pt},
  geomarrow/.style={arrow, draw=teal!75!black}
]
\node[inner sep=0pt] (plant) at (1.63,.19)
  {\includegraphics[width=33mm]{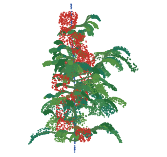}};
\node[font=\footnotesize\bfseries] at (1.63,1.88) {Segmented plant};

\node[card, text width=20mm] (sample) at (4.38,.80)
  {\textbf{Sample points}\\128 per organ};
\node[features, text width=21mm] (encode) at (7.10,.80)
  {\textbf{Organ encoder}\\PointNet++ or VN};
\node[features, text width=21mm] (project) at (9.83,.80)
  {\textbf{Linear backbone}\\Organ features};
\node[occlusion, text width=23mm] (attention) at (12.74,.80)
  {\textbf{Leaf self-attention}\\18 viewing directions};
\node[card, text width=20mm, minimum height=7mm] (fraction) at (15.83,1.29)
  {\textbf{Fruit occlusion}};
\node[card, text width=20mm, minimum height=7mm] (ranking) at (15.83,.31)
  {\textbf{Leaf ranking}};

\node[geometry, minimum width=68mm, minimum height=13.7mm] (frame) at (8.57,-1.03) {};
\begin{scope}[shift={(5.95,-1.11)}]
  \fill[orange!75!red] (0,0) circle (.15);
  \fill[green!45!black, rotate around={24:(.39,.24)}] (.39,.24)
    ellipse [x radius=.18,y radius=.083];
  \draw[geomarrow] (0,0) -- (0,.43) node[above, inner sep=.8pt] {\scriptsize $z$};
  \draw[geomarrow] (0,0) -- (.43,-.18) node[right, inner sep=1.2pt] {\scriptsize $x$};
  \draw[teal!75!black, line width=.65pt] (0,0) -- (-.34,-.13);
\end{scope}
\node[align=left, anchor=west, inner sep=0pt] at (6.70,-1.03)
  {\textbf{Fruit frame from point means}\\Leaf positions and organ extents};

\draw[arrow] (2.93,.80) -- (sample.west);
\draw[arrow] (sample) -- (encode);
\draw[arrow] (encode) -- (project);
\draw[arrow] (project) -- (attention);
\draw[geomarrow, rounded corners=2pt] (sample.south) |- (frame.west);
\draw[geomarrow, rounded corners=2pt] (frame.east) -| (attention.south);
\coordinate (split) at (14.33,.80);
\draw[black!72, line width=.65pt] (attention.east) -- (split);
\draw[arrow, rounded corners=2pt] (split) |- (fraction.west);
\draw[arrow, rounded corners=2pt] (split) |- (ranking.west);
\fill[black!72] (split) circle (1.05pt);

\draw[black!20] (13.05,-.35) -- (13.05,-2.16);
\begin{scope}[
  organ/.style={draw, rounded corners=5pt, font=\footnotesize, inner xsep=2.8pt, inner ysep=2pt},
  attachment/.style={draw=black!57, line width=.55pt},
  hides/.style={-{Latex[length=1.35mm,width=.95mm]}, dashed, draw=violet!78!black, line width=.6pt}
]
  \node[font=\footnotesize\bfseries] at (15.10,-.44) {Example scene graph};
  \node[organ, draw=blue!60!black, fill=blue!7] (stem) at (13.63,-1.47) {Stem};
  \node[organ, draw=orange!70!black, fill=orange!9] (peduncle) at (15.01,-1.47) {Peduncle};
  \node[organ, draw=red!65!black, fill=red!8] (fruit) at (16.41,-1.47) {Fruit};
  \node[organ, draw=green!48!black, fill=green!9] (leaf1) at (14.94,-.96) {Leaf 1};
  \node[organ, draw=green!48!black, fill=green!9] (leaf2) at (14.94,-1.98) {Leaf 2};
  \draw[attachment] (stem) -- (peduncle) -- (fruit);
  \draw[attachment] (stem) -- (leaf1) (stem) -- (leaf2);
  \draw[hides] (leaf1.east) to[bend left=12] (fruit.north west);
  \draw[hides] (leaf2.east) to[bend right=12] (fruit.south west);
\end{scope}
\end{tikzpicture}%
}
\caption{Occlusion prediction with the Linear model. The head uses organ features and fruit-frame geometry
to score each view. In the example scene graph, solid edges show attachments from separate prediction
heads and dashed arrows show occlusion in one view.}
\label{fig:pipeline}
\end{figure*}

\section{Related Work}

\textbf{Viewpoint selection for fruit monitoring.}
Volumetric approaches \cite{zaenker2021,marangoz2022} use 3D 
representations to select informative viewpoints for fruit 
position and size estimation. FF3D \cite{ff3d2024} estimates 
occlusion by integrating the density of 3D Gaussians along 
the camera-to-fruit direction. Lehnert et al.\ \cite{lehnert2019} 
use visibility-driven visual servoing, while Ren and Miao 
\cite{ren2026mapless} predict camera movements from RGB-based 
occlusion estimates. However, these methods do not explicitly 
reason about individual occluding organs across viewpoints, 
limiting their ability to guide physical interactions with 
the plant.

\textbf{Identification of occluding organs.}
Gursoy et al.\ \cite{gursoy2024occlusion} estimate fruit occlusion 
from RGB-D data and identify the main occluding branch.
Menon et al.\ \cite{sgdor} introduce SG-DOR, a scene-graph 
framework that predicts organ attachments, viewpoint-dependent 
fruit occlusion, and individual leaf contributions.

\textbf{Geometric invariance and equivariance.}
Equivariant architectures incorporate geometric symmetries 
directly into the learning process \cite{cohen2016,egnn,vn}.
In robotic manipulation, rotational equivariance has been 
shown to improve sample efficiency \cite{so2rl,eqtransporter}.
In contrast to approaches that enforce geometric symmetries 
through architectural design, we investigate the interplay 
between coordinate representations and network architectures, 
showing how an appropriate geometric representation can 
simplify the learning architecture.

\section{Problem Definition}
Given a plant point cloud segmented into organs, with gravity along $-z$, we aim to predict a graph
$G=(V,\phi,E,\psi,O,\omega)$, where $V$ is the set of organs, $\phi$ gives their classes (stem, leaf, peduncle and fruit), and
$E$ and $\psi$ give the edges and their types (attachment or leaf occlusion). For a fruit $f$ and direction
$d$, $O(f,d)$ is the fraction of $f$ hidden and $\omega(\ell,f,d)$ is the occlusion score of leaf $\ell$.
A leaf has a directed occlusion edge to a fruit if it has a positive score in at least one of the 18
fruit-local directions. 
\section{Architectures}
\label{sec:method}
We start from the SG-DOR model, which employs a PointNet++ \cite{pointnetpp} encoder to process individual organ instances, followed by a classifier that predicts their initial organ classes. A candidate graph is then constructed based on the geometry of the plant and combined with the features extracted by the point encoder. The graph is then processed by a backbone GNN, whose output is fed into four prediction modules for organ classification, attachment prediction, geometric regression, and direction-dependent occlusion estimation. In this section, we describe the alternative components of this pipeline.
Figure~\ref{fig:pipeline} shows the proposed model.

\textbf{Organ features and candidate graph.}
For each organ instance $i$, we uniformly sample 128 points 
and center them by subtracting their centroid 
$\mu_i = \frac{1}{128}\sum_{k=1}^{128} p_k$.
The resulting centered point cloud is processed by a point encoder. 
We consider two alternative encoders: PointNet++, as in the original 
SG-DOR model, and Vector Neurons \cite{vn}, which we use together 
with the gravity direction to obtain rotation-equivariant point features. For each organ, the point features and organ class probabilities 
are concatenated and projected into a 128-dimensional feature space 
through a linear layer. When organ classes are known, we use one-hot 
vectors instead of predicted class probabilities. The candidate graph $G_C=(V,E_C)$ is constructed by connecting each 
organ to its eight nearest neighbors and up to 64 neighbors within 
a distance of 0.15\,m. Additionally, each non-stem organ is connected 
to its two closest stems in the horizontal plane. All distances 
are computed using the centroids of the sampled organ point clouds.

\textbf{Backbones.}
We compare four backbones: two GNN architectures, namely the ResGINE 
used in SG-DOR \cite{gine} and an axial variant of EGNN \cite{egnn}, 
a per-organ residual MLP, and a linear projection.
Axial EGNN uses horizontal and full Euclidean distances, together 
with signed height differences, and updates the horizontal and 
vertical coordinate components separately. This design preserves 
equivariance under rotations around the gravity axis, provided 
that the input features are invariant and the candidate graph 
remains unchanged under such rotations.

\textbf{Prediction heads.}
We retain the original SG-DOR prediction heads for organ 
classification, attachment prediction, and geometric regression, 
as well as the leaf attention mechanism for estimating occlusion 
across the 18 candidate viewing directions.

In the original SG-DOR model, a linear layer predicts an offset 
$\delta_i$ in the world frame, which is added to the organ centroid 
to obtain the estimated center $c_i = \mu_i + \delta_i$. 
These centers are used to construct the fruit reference frame 
and compute relative leaf--fruit positions. However, a linear 
layer acting on invariant features produces an invariant offset 
rather than an equivariant one, preventing the estimated centers 
from consistently following rotations of the plant.
To address this limitation, we directly use the organ centroids, 
setting $c_i = \mu_i$. The fruit reference frame $R_f$ is defined 
such that its $z$-axis points upwards and its $x$-axis points 
towards the nearest stem in the horizontal plane. Assuming 
corresponding point samples and a unique nearest stem at a 
nonzero horizontal distance, the reference frame is equivariant 
under rotations around the gravity axis. Consequently, the 
relative leaf--fruit displacement expressed in this frame,
$R_f^\top(c_\ell-c_f)$, is invariant under such rotations.
While SG-DOR already expresses relative displacements in the 
fruit reference frame, organ extents are computed along the 
world axes, making them rotation-dependent. We instead compute 
organ extents in the fruit reference frame by projecting the 
sampled points onto its axes and measuring the range along 
each axis.

\textbf{Occlusion attention.}
For each fruit, the SG-DOR occlusion module applies self-attention 
to the surrounding leaves, allowing them to exchange information.
This operation is performed once and shared across all 18 candidate 
viewing directions. Each leaf combines the organ features 
with its geometry relative to the fruit, including relative 
displacement, distance, and organ extents.
For each viewing direction, the module additionally considers 
the leaf depth along the viewing direction and its perpendicular 
distance from the viewing axis. A query constructed from the fruit 
features and the viewing direction assigns a score to each leaf.
The resulting leaf features are aggregated to estimate the total 
occluded fraction of the fruit, while a separate scoring mechanism 
ranks the occluding leaves.
By expressing relative positions and organ 
extents in the fruit reference frame and using invariant organ 
features, we ensure that the predicted occlusion scores and 
leaf rankings are invariant.

\section{Experiments}
\label{sec:experiments}

We ask whether the proposed models predict consistently under rotation
(RQ1), transfer from synthetic to real crops (RQ2), which of their
components are needed and how robust they are (RQ3), and whether they support active perception
(RQ4).

\subsection{Experimental Setup}
We use SG-DOR's z-buffer labels \cite{sgdor}.
We report leaf-ranking NDCG@3 \cite{ndcg}, Dir~F1 for occluded views and Edge~F1 for attachments.
For each F1 score, we report the best value over thresholds on the evaluation data. For viewpoint
selection, we choose $\hat d_f=\arg\min_d\hat O(f,d)$. The regret,
$O(f,\hat d_f)-\min_d O(f,d)$, is the extra occlusion relative to the best candidate view.
The SG-DOR benchmark \cite{sgdor} has 640 training and 160 validation scenes. We use xyz inputs, 128
points per organ, local crops with occlusion augmentation and 100 training epochs. We use the same validation split for checkpoint selection by
Dir~F1 and for reporting across 3 seeds, on fixed crops (1,183 fruits, 15,432 ranking items). All models are trained using the same loss functions and loss weights as in SG-DOR \cite{sgdor}.
For the ResGINE rotation-augmentation baseline, we turn each training input about gravity by an
angle drawn uniformly from $0^\circ$ to $360^\circ$. Occlusion labels stay in the fruit frame.
At evaluation, we test fixed and random per-scene rotations. The main tables average NDCG@3 over batches on
synthetic scenes and pool items on real scans. Parentheses after table means give the sample SD
across seeds in the last reported digits. For example, 0.949(1) means $0.949\pm0.001$.
%Confidence intervals use 2,000 scene-bootstrap resamples.

\begin{figure}[t]
\centering

\includegraphics[width=\columnwidth]{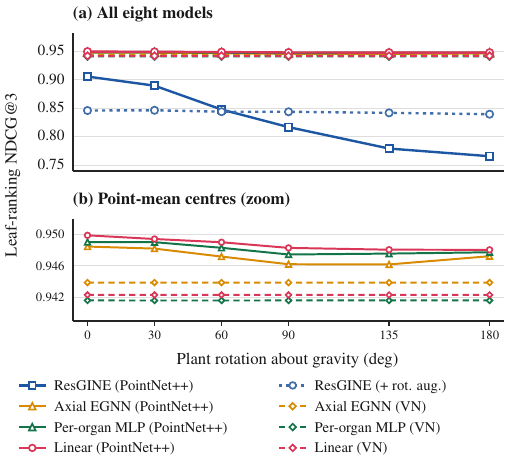}
\caption{Leaf-ranking NDCG@3 under rotations about gravity (160 synthetic scenes, three seeds).
The lower panel shows the six models with point-mean centers.}
\label{fig:yaw}
\end{figure}
\begin{table}[t]
\centering
\caption{Synthetic benchmark (three seeds).  NDCG@3 scores leaf ranking, Dir F1 scores view occlusion, and Edge F1 scores attachments.
$\Delta$view is the percentage of fruits whose chosen view changes at $90^\circ$.}
\label{tab:main}
\setlength{\tabcolsep}{1.8pt}
\resizebox{\columnwidth}{!}{%
\begin{tabular}{@{}lcccccc@{}}
\toprule
 & \multicolumn{2}{c}{NDCG@3} & Dir F1 & \multicolumn{2}{c}{Edge F1} & $\Delta$view \\
Model & $0^\circ$ & $90^\circ$ & $0^\circ$ & $0^\circ$ & $90^\circ$ & (\%) \\
\midrule
ResGINE (PointNet++) & \msd{0.906}{7} & \msd{0.817}{21} & \msd{0.795}{8} & \msd{0.936}{9} & \msd{0.889}{5} & \msd{44.8}{20} \\
ResGINE (+ rot. aug.) & \msd{0.846}{10} & \msd{0.844}{19} & \msd{0.741}{12} & \msd{0.899}{11} & \msd{0.898}{12} & \msd{36.5}{69} \\
Axial EGNN (PointNet++) & \msd{0.9485}{4} & \msd{0.946}{1} & \textbf{\msd{0.838}{3}} & \textbf{\msd{0.983}{2}} & \textbf{\msd{0.929}{5}} & \msd{9.6}{8} \\
Axial EGNN (VN) & \msd{0.944}{2} & \msd{0.944}{2} & \msd{0.824}{5} & \msd{0.922}{17} & \underline{\msd{0.922}{17}} & \textbf{\msd{0.0}{0}} \\
Per-organ MLP (PointNet++) & \underline{\msd{0.949}{2}} & \underline{\msd{0.947}{2}} & \underline{\msd{0.826}{2}} & \underline{\msd{0.976}{1}} & \msd{0.897}{5} & \msd{9.7}{7} \\
Per-organ MLP (VN) & \msd{0.942}{3} & \msd{0.942}{3} & \msd{0.808}{5} & \msd{0.892}{6} & \msd{0.892}{6} & \textbf{\msd{0.0}{0}} \\
Linear (PointNet++) & \textbf{\msd{0.950}{2}} & \textbf{\msd{0.948}{2}} & \underline{\msd{0.826}{3}} & \msd{0.964}{3} & \msd{0.887}{6} & \underline{\msd{8.6}{19}} \\
Linear (VN) & \msd{0.942}{4} & \msd{0.942}{4} & \msd{0.806}{9} & \msd{0.881}{7} & \msd{0.881}{7} & \textbf{\msd{0.0}{0}} \\
\bottomrule
\end{tabular}%
}
\end{table}
\subsection{Synthetic Benchmark (RQ1)}

\textbf{Rotation and accuracy.}
All models using the proposed geometric 
representation outperform the original SG-DOR at both angles.
The three PointNet++ variants achieve NDCG@3 scores between 
0.946 and 0.948 at $90^\circ$, with the linear backbone 
achieving the highest ranking accuracy at both angles.
The original ResGINE model achieves an NDCG@3 of 0.906 at 
$0^\circ$, which decreases to 0.817 at $90^\circ$.
Training with random rotations reduces this performance gap 
(0.846 versus 0.844), but at the cost of lower accuracy at 
$0^\circ$ (Table~\ref{tab:main}).
Figure~\ref{fig:yaw} shows that the NDCG@3 of ResGINE decreases steadily with the
rotation angle, whereas all proposed models remain nearly constant.
%Figure~\ref{fig:yaw} illustrates the sensitivity of the 
%different models to rotations across a range of angles.

\textbf{Viewpoint selection and attachment prediction.}
Under a rotation of $90^\circ$, the original SG-DOR changes 
the selected viewing direction for 44.8\% of fruits, while 
rotation augmentation reduces this percentage to 36.5\%.
The three PointNet++ models using the proposed geometric 
representation further reduce this percentage to 8.6--9.7\%, 
whereas all VN-based models preserve the selected viewing 
direction for every fruit.
Axial EGNN (PointNet++) achieves the highest Dir F1 at 
$0^\circ$ (0.838) and Edge F1 at both $0^\circ$ and $90^\circ$ 
(0.983 and 0.929, respectively).
While the Edge F1 of Linear (PointNet++) decreases from 
0.964 to 0.887, Linear (VN) maintains a score of 0.881.
Both linear models achieve an average view regret of 
3.4--3.6 percentage points under random rotations.

\begin{table}
\centering
\caption{NDCG@3 on real Crops3D scans (three seeds). Zero-shot uses the model trained on synthetic peppers.
Fine-tuned uses training on other plants or folds of the target crop.}
\label{tab:real}
\setlength{\tabcolsep}{3.0pt}
\begin{tabular}{@{}lcccc@{}}
\toprule
 & \multicolumn{2}{c}{Tomato} & \multicolumn{2}{c}{Maize} \\
Model & Zero-shot & Fine-tuned & Zero-shot & Fine-tuned \\
\midrule
ResGINE (PointNet++) & \msd{0.412}{45} & \msd{0.786}{18} & \msd{0.615}{37} & \msd{0.768}{22} \\
Axial EGNN (PointNet++) & \underline{\msd{0.937}{2}} & \textbf{\msd{0.940}{1}} & \underline{\msd{0.841}{5}} & \underline{\msd{0.847}{1}} \\
Axial EGNN (VN) & \textbf{\msd{0.939}{1}} & \textbf{\msd{0.940}{1}} & \msd{0.831}{4} & \msd{0.843}{4} \\
Per-organ MLP (PointNet++) & \msd{0.936}{2} & \msd{0.9380}{4} & \textbf{\msd{0.844}{10}} & \textbf{\msd{0.850}{5}} \\
Per-organ MLP (VN) & \textbf{\msd{0.939}{2}} & \msd{0.938}{2} & \msd{0.840}{10} & \msd{0.834}{6} \\
Linear (PointNet++) & \msd{0.936}{1} & \msd{0.938}{1} & \msd{0.836}{3} & \msd{0.845}{7} \\
Linear (VN) & \textbf{\msd{0.939}{2}} & \underline{\msd{0.939}{1}} & \msd{0.833}{16} & \msd{0.841}{10} \\
\bottomrule
\end{tabular}
\end{table}

\subsection{Transfer to Real Scans (RQ2)}

\textbf{Setup.} We evaluate the generalization capabilities of the proposed 
models on Crops3D \cite{crops3d}, which provides real tomato 
and maize point clouds with semantic organ labels but without 
instance-level annotations. We automatically construct organ 
instances using a single stem node, k-means leaf patches of 
600 voxels at 4\,mm resolution, and fruit-sized segments or 
connected ear components. Occlusion labels are computed using 
the same z-buffer renderer as for the synthetic dataset.
%Among the three considered leaf segmentation granularities, we report results for the intermediate one.
%The tomato dataset comprises 10 scans of 7 plants with fruits, with 1,070 fruit segments, while the maize dataset comprises 21 scans with 40 ears.
All models receive the semantic organ 
classes as input. 
Tomato comprises 10 scans of 7 plants and maize 21 scans with 40 ears.
For fine-tuning, we adopt a leave-one-plant-out 
protocol for tomato and five-fold cross-validation for maize, 
training for 20 epochs and evaluating the final checkpoint.

\textbf{Results.} As shown in Table~\ref{tab:real}, all proposed models substantially 
outperform ResGINE in both settings.
Without fine-tuning, they reach NDCG@3 scores 
of 0.936--0.939 on tomato and 0.831--0.844 on maize, compared 
to 0.412 and 0.615 for ResGINE. 
Remarkably, even after fine-tuning on the target crop, ResGINE (0.786 and 0.768) remains below all proposed models
without fine-tuning. 
The linear backbone achieves competitive performance 
despite its simpler architecture, reaching 0.936 on tomato and 
0.836 on maize with PointNet++.

Interestingly, all VN-based models achieve the same zero-shot 
NDCG@3 of 0.939 on tomato, with low variability across seeds, 
regardless of the backbone architecture. Their performance 
remains nearly unchanged after fine-tuning, with scores 
ranging from 0.938 to 0.940. This suggests that, for this crop, 
invariant organ features reduce the dependence on the choice 
of backbone architecture.

Fine-tuning provides only marginal improvements for most of 
the proposed models, suggesting that the learned representations 
generalize well across both crop species and data sources. 

\subsection{Ablations and Robustness (RQ3)}

\begin{table}[t]
\centering
\caption{Ablations with point-mean centers and fruit-frame extents (three seeds).
}
\label{tab:no-message-passing}
\small
\setlength{\tabcolsep}{2pt}
\resizebox{\columnwidth}{!}{%
\begin{tabular}{@{}lccccc@{}}
\toprule
\multicolumn{6}{@{}l}{\textbf{Message passing and leaf self-attention }} \\
 & Message & Leaf & \multicolumn{3}{c}{NDCG@3} \\
\cmidrule(l){4-6}
Model & passing & attention & $0^\circ$ & Random & Maize \\
\midrule
Axial EGNN (66 ch.) & Yes & Yes & \underline{\msd{0.949}{1}} & \underline{\msd{0.9477}{2}} & \underline{\msd{0.842}{8}} \\
Axial EGNN (66 ch.) & Yes & No & \msd{0.934}{3} & \msd{0.934}{3} & \msd{0.817}{14} \\
Per-organ MLP (PointNet++)& No & Yes & \underline{\msd{0.949}{2}} & \textbf{\msd{0.948}{2}} & \textbf{\msd{0.844}{10}} \\
Per-organ MLP (PointNet++) & No & No & \msd{0.930}{4} & \msd{0.929}{4} & \msd{0.818}{6} \\
Linear (PointNet++) & No & Yes & \textbf{\msd{0.950}{2}} & \textbf{\msd{0.948}{3}} & \msd{0.836}{3} \\
Linear (VN) & No & Yes & \msd{0.942}{4} & \msd{0.942}{4} & \msd{0.833}{16} \\
\bottomrule
\end{tabular}%
}
\end{table}

\textbf{Removing graph message passing.}
With leaf self-attention, the per-organ MLP and the linear 
backbone achieve synthetic ranking scores comparable to 
those of Axial EGNN (Table~\ref{tab:no-message-passing}).
In particular, the linear backbone achieves the highest 
NDCG@3 at $0^\circ$ (0.950) and matches the per-organ MLP 
under random rotations (0.948).
On maize, the per-organ MLP achieves the highest zero-shot 
NDCG@3 (0.844), followed by Axial EGNN (0.842) and the 
linear backbone (0.836).
These results suggest that a GNN backbone may be redundant 
for leaf ranking when leaf self-attention is used. 
This is consistent with the fact that self-attention itself 
performs message passing over a complete graph of candidate 
leaves, allowing information to be exchanged even between 
leaves that are not connected in the original candidate graph \cite{joshi2025transformers}.

\textbf{Removing leaf self-attention.}
Removing leaf self-attention reduces NDCG@3 at $0^\circ$ 
from 0.949 to 0.934 for Axial EGNN and from 0.949 to 0.930 
for the per-organ MLP.
A similar decrease is observed under random rotations 
and on maize, where the scores drop from 0.842 to 0.817 
and from 0.844 to 0.818, respectively.
In the absence of leaf self-attention, graph message 
passing provides a small improvement on synthetic scenes.
These observations suggest that leaf self-attention plays 
a more important role than graph message passing in leaf 
ranking.

\textbf{Effect of the point encoder.}
Replacing PointNet++ with VN slightly reduces ranking 
accuracy at $0^\circ$ but preserves the selected viewing 
direction for every fruit under a rotation of $90^\circ$, 
regardless of the backbone.
Moreover, all VN-based models maintain their Edge F1 
scores under rotation, whereas all PointNet++ variants 
exhibit a decrease.
With VN, replacing the per-organ MLP with a linear 
projection maintains the same NDCG@3 (0.942) and viewpoint 
consistency, with only a small reduction in Edge F1 
(from 0.892 to 0.881).
From a theoretical perspective, VN is preferable because, 
combined with the proposed geometric representation, it 
allows the entire pipeline to respect the rotational 
symmetries of the problem by construction, rather than 
learning them from data.

\textbf{Robustness to segmentation errors.}
We evaluate the robustness of all eight models to segmentation 
errors by replacing ground-truth organ instances with predicted 
instances on the synthetic validation scenes. The predicted 
leaf instances achieve a mean best-match IoU of 0.91 within 
the evaluated crops. Linear (PointNet++) and Linear (VN) 
achieve NDCG@3 scores of $0.854\pm0.004$ and $0.848\pm0.004$, 
respectively, while the Axial EGNN and per-organ MLP variants 
achieve scores between 0.848 and 0.853.
All proposed models outperform the original ResGINE (0.808) 
and its rotation-augmented variant (0.756).
Results are averaged over three seeds. To isolate the effect of segmentation errors, we retain the 
ground-truth crop regions and associate the annotated fruit 
queries and candidate leaves with their corresponding predicted 
segments. Thus, this experiment evaluates robustness to 
segmentation errors rather than the performance of a fully 
automatic pipeline.

\textbf{Sensitivity to gravity estimation errors.}
To assess the sensitivity of the proposed models to errors 
in gravity estimation, we rotate the input point clouds 
by $2^\circ$, $5^\circ$, and $10^\circ$ around a horizontal 
axis, while retaining the original ground-truth labels.
The NDCG@3 decreases by 0.121, 0.361, and 0.531 for 
Linear (PointNet++) and by 0.118, 0.354, and 0.559 for 
Linear (VN), respectively, averaged over three seeds.
However, errors in gravity estimation affect the orientation 
of the fruit reference frame, such that the same direction 
index may correspond to a different physical viewpoint.
Consequently, the observed performance degradation reflects 
both viewpoint misalignment and leaf ranking errors.

\subsection{Iterative View Selection from Partial Point Clouds (RQ4)}

We conduct a pilot study on 160 synthetic scenes to evaluate  iterative viewpoint selection from partial point clouds. We initialize the observed point cloud by rendering either one  side view or two opposite views using a z-buffer renderer.
For each initially visible fruit, the model selects the 
unvisited viewing direction with the lowest predicted occlusion.
The newly observed points are merged with the current point cloud, and the process is repeated.
We use ground-truth organ instances and annotated fruit 
reference frames, while viewpoint occlusion is evaluated 
using full-scene labels.

As shown in Table~\ref{tab:iterative-views}, all evaluated 
models achieve substantially higher success rates than random viewpoint selection. Starting from a single initial view, Axial EGNN (VN) achieves the highest success rate after one selection (66.03\%).
After three selections, all proposed models achieve similar success rates, ranging from 96.53\% to 96.88\%, compared to 95.02\% for the original SG-DOR and 76.39\% for random selection.
Results with two initial views follow the same pattern, with only small
differences between the proposed architectures.
%With two initial views, Axial EGNN (PointNet++) achieves the highest success rate after one selection (78.83\%), while Axial EGNN (VN) achieves the highest success rate after three selections (97.26\%). However, the differences between the proposed architectures remain small, with both linear models achieving competitive results.

Starting from a single initial view, NDCG@3 increases from 
0.742 to 0.885 for Linear (PointNet++) and from 0.763 to 
0.881 for Linear (VN) after two additional rounds.
These results suggest that progressively acquiring new 
observations improves both leaf ranking and viewpoint 
selection, without requiring a GNN-based backbone.

\begin{table}[!t]
\centering
\caption{Iterative viewpoint selection from partial point clouds.
Success rates indicate the percentage of fruits for which at 
least one selected viewpoint yields an occlusion below 20\%.
Results are averaged over three seeds, except for random 
selection, which is evaluated in a single run.}
\label{tab:iterative-views}
\setlength{\tabcolsep}{1.6pt}
\resizebox{\columnwidth}{!}{%
\begin{tabular}{@{}lcccc@{}}
\toprule
& \multicolumn{2}{c}{One initial view} & \multicolumn{2}{c}{Two initial views} \\
\cmidrule(lr){2-3}\cmidrule(l){4-5}
Method & 1 choice & 3 choices & 1 choice & 3 choices \\
\midrule
ResGINE (PointNet++) & \msd{63.60}{167} & \msd{95.02}{20} & \msd{76.32}{134} & \msd{96.52}{61} \\
Axial EGNN (PointNet++) & \underline{\msd{64.93}{97}} & \msd{96.53}{46} & \textbf{\msd{78.83}{144}} & \msd{97.10}{31} \\
Axial EGNN (VN) & \textbf{\msd{66.03}{56}} & \msd{96.64}{20} & \underline{\msd{78.79}{51}} & \textbf{\msd{97.26}{13}} \\
Per-organ MLP (PointNet++) & \msd{63.54}{235} & \textbf{\msd{96.88}{63}} & \msd{77.56}{105} & \msd{97.03}{29} \\
Per-organ MLP (VN) & \msd{63.43}{184} & \msd{96.59}{61} & \msd{77.95}{118} & \msd{96.87}{65} \\
Linear (PointNet++) & \msd{63.66}{113} & \underline{\msd{96.82}{53}} & \msd{78.45}{70} & \msd{97.10}{12} \\
Linear (VN) & \msd{63.31}{50} & \textbf{\msd{96.88}{35}} & \msd{77.52}{103} & \msd{96.87}{42} \\
Random & 44.79 & 76.39 & 43.45 & 79.03 \\
\bottomrule
\end{tabular}%
}
\end{table}
\subsection{Ongoing Evaluation}\label{subsec:ongoingevaluation}
We are currently extending our experiments to a closed-loop 
perception-action setting in Isaac Sim and on real plants 
across different crop species. Starting from a partial \mbox{RGB-D} 
observation, the robot selects the next viewpoint or an 
occluding leaf to displace. After each action, the scene 
representation is updated and occlusion predictions are 
recomputed. We evaluate fruit visibility, viewpoint regret, 
the number of acquired views, and visibility gain after leaf 
displacement, comparing our models against SG-DOR and 
geometry-based strategies.
\begin{comment}

\section{Stage 2 Plan}

In Stage 2, we will investigate whether the geometric 
consistency observed in our preliminary experiments 
translates into more reliable robotic perception and 
action decisions.

\textbf{Active perception.}
We will evaluate iterative viewpoint selection in Isaac 
Sim and on real pepper and tomato plants, updating the 
segmented point cloud after each acquired RGB-D view. 
We will estimate fruit reference frames from partial 
observations rather than using annotated frames. 
We will compare random selection, geometry-based 
selection, SG-DOR and our variants in terms of 
visibility, regret and number of acquired views.

\textbf{Geometry versus architecture.}
Through controlled comparisons using identical 
backbones and different geometric representations, 
we will investigate their respective contributions 
to prediction accuracy, rotational consistency and 
viewpoint selection. We will also evaluate inference 
time and sensitivity to gravity estimation errors.

\textbf{Interactive perception.}
We will investigate whether the predicted leaf rankings 
can guide manipulation decisions. Starting from a 
partially occluded fruit, we will displace the 
top-ranked leaf and measure the resulting visibility 
gain, comparing it with alternative leaf selections 
under the same displacement constraints.
\end{comment}

\section{Summary}
We analyzed the rotational symmetries of occlusion reasoning for fruit viewpoint selection and expressed the plant geometry in a fruit reference frame that respects them. 
With this representation, a per-organ linear projection followed by leaf self-attention performs comparably to state-of-the-art GNN-based architectures for leaf ranking, and the resulting model transfers from synthetic peppers to real tomato and maize without fine-tuning, outperforming SG-DOR~\cite{sgdor} even after it is fine-tuned on these crops. 
This suggests that the representation should respect the symmetries of the task before architectural complexity is added. 
In our pilot study, we showed that the model's predictions improve as new views are acquired from partial observations.
How errors in gravity estimation and segmentation affect a fully automatic pipeline for closed-loop
perception-action will be addressed in our ongoing evaluation. 
%Stage 2. 
%We have shown that respecting the geometric symmetries of occlusion reasoning enables simpler learning architectures without compromising leaf-ranking accuracy. A per-organ linear projection followed by leaf self-attention performs comparably to GNN-based architectures, suggesting that self-attention already captures the relevant interactions between leaves.  Despite being trained exclusively on synthetic pepper plants, it generalizes to real tomato and maize scans without fine-tuning, achieving NDCG@3 scores of 0.939 and 0.833. Furthermore, our iterative viewpoint selection pilot study shows that, starting from a single partial observation, the model identifies a view with less than 20\% occlusion for 96.9\% of initially visible fruits within three selections. 
Although we focus on agricultural robotics, the underlying geometric principles could extend to other robotic perception tasks involving partially occluded objects.

\section*{Acknowledgments}

The authors acknowledge the use of ChatGPT (OpenAI)
and Claude (Anthropic) for assistance with code
development, debugging, language editing, and improving the clarity and readability of the manuscript.
The authors assume full responsibility for the scientific content and results presented in this work.

\bibliographystyle{plainnat}
\bibliography{refs}
\end{document}